\pdfoutput=1
\documentclass[11pt,a4paper]{article}
\usepackage[T1]{fontenc}
\usepackage[utf8]{inputenc}
\usepackage{newtxtext,newtxmath}
\usepackage[a4paper,margin=1in]{geometry}
\usepackage{amsmath,booktabs,tabularx,array,multirow,graphicx,caption,microtype,enumitem,xcolor,placeins}
\usepackage[numbers,sort&compress]{natbib}
\usepackage[colorlinks=true,allcolors=blue!50!black]{hyperref}
\setlist{itemsep=2pt,topsep=4pt}
\newcommand{\B}{Bilge-9B}
\newcommand{\G}{Gemma-2-9b}
\newcommand{\Q}{Qwen3-8B}

\title{\textbf{Bilge-9B on a Single Laptop: A Local Evaluation of a Turkish Base Language Model against Gemma-2-9b and Qwen3-8B}}
\author{\.{I}slim \"Ocalan$^{1}$ \qquad Ferhat U\c{c}ar$^{2}$ \qquad Sercan Karaka\c{s}$^{3,*}$\\[4pt]
{\normalsize $^{1}$Institute of Software and Informatics Research, F{\i}rat University, Elaz{\i}\u{g}, T\"urkiye}\\
{\normalsize $^{2}$Department of Software Engineering, Faculty of Technology, F{\i}rat University, Elaz{\i}\u{g}, T\"urkiye}\\
{\normalsize $^{3}$Department of Linguistics, The University of Chicago, Chicago, IL, USA}\\[2pt]
{\normalsize $^{*}$Corresponding author: \texttt{skarakas@uchicago.edu}}}
\date{December 2026}

\begin{document}
\maketitle

\begin{abstract}
\noindent Bilge-9B-Base is an open-weight Turkish base model that T\"UB\.ITAK B\.ILGEM released in December 2026, and its developers have not published the protocol behind the benchmark scores on its model card. We evaluate the model on one laptop with 64~GB of unified memory and compare it with two base models of the same size, Gemma-2-9b and Qwen3-8B-Base, under one fixed protocol. The evaluation covers ten multiple-choice tasks with 9,071 items, 2,400 minimal pairs from TurBLiMP, and 511,026 characters of Turkish text. Bilge-9B obtains the best result of the three models in Turkish grammar (95.4\% on TurBLiMP), in the prediction of recent Turkish text (0.671 bits per character), and in tokenizer efficiency (1.55 tokens per word). It also has the highest accuracy on two small question sets on Turkish culture and proverbs that we wrote for this study, although its margin over Gemma-2-9b on these sets is not statistically significant. Gemma-2-9b is ahead on all six Turkish benchmarks of reading comprehension, commonsense, and curriculum knowledge, by up to 17.6 points. Quantization to 4 bits reduces the memory of Bilge-9B from 16.9 to 4.8~GB and costs it up to 9.7 points of accuracy, whereas Gemma-2-9b loses at most 2.1 points. The weights of Bilge-9B are uncorrelated with those of Qwen3-8B, which is consistent with training from scratch.
\end{abstract}

\section{Introduction}

In December 2026, T\"UB\.ITAK B\.ILGEM released the Bilge family of open-weight Turkish language models \cite{bilge}. The 9-billion-parameter member of the family, Bilge-9B-Base, is described as trained from scratch on Turkish, English, mathematics, and code. The model card reports that Bilge-9B-Base is ahead of Gemma-2-9b \cite{gemma2} and Qwen3-8B-Base \cite{qwen3} on the average of four Turkish benchmarks. The card does not state the prompt format, the number of demonstrations, or the scoring rule, and the reported scores therefore cannot be reproduced or extended to other tasks.

This paper asks three questions about the model. The first is whether a researcher without access to data-center hardware can run and evaluate it. The second is where the model stands in Turkish relative to base models of the same size when all three models are evaluated under one fixed protocol. The third is what the model loses when it is quantized to a size that fits on common consumer hardware.

\begin{figure}[t]
\centering
\includegraphics[width=0.95\linewidth]{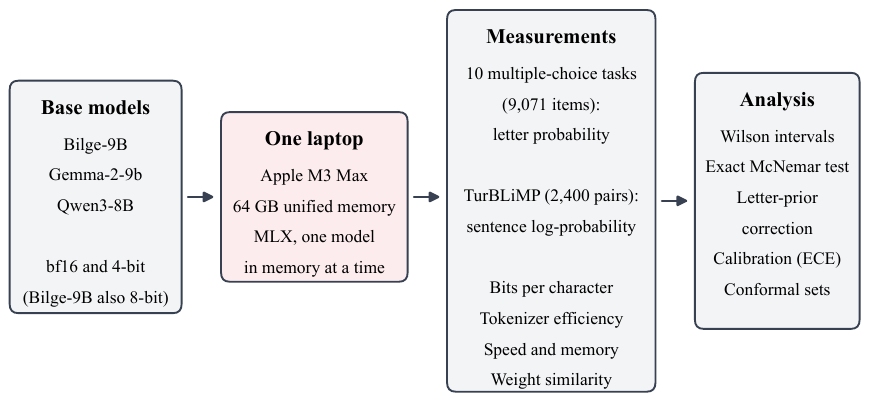}
\caption{Design of the study. Three base models are run at two or three precisions on one laptop, six kinds of measurement are taken, and the multiple-choice results are analyzed with four statistical tools.}\label{fig:pipeline}
\end{figure}

We answer these questions with measurements that were all taken on one Apple M3 Max laptop with the MLX framework \cite{mlx}. Bilge-9B-Base is a base model without a chat template, so it continues text and assigns probabilities to text. We therefore compare it only with other base models, and we score every task from next-token probabilities or sentence log-probabilities instead of generated answers. Direct probability measurements of this kind have been reported to reflect the linguistic knowledge of a model more faithfully than prompted judgments \cite{hu_levy}. Evaluation formats with greater auxiliary demands can also lower the measured performance of a model \cite{hu_frank}. Figure~\ref{fig:pipeline} summarizes the design of the study.

The contributions of the paper are as follows.
\begin{enumerate}
\item We report an independent evaluation of Bilge-9B-Base against Gemma-2-9b and Qwen3-8B-Base on ten multiple-choice tasks, a benchmark of grammatical minimal pairs, and two text corpora, with one documented protocol for all models.
\item We show that Bilge-9B is ahead on measures of the Turkish language foundation (grammar, text prediction, and tokenization), whereas Gemma-2-9b is ahead on benchmark tasks of comprehension and knowledge that are scored from option letters.
\item We show that accuracy from letter probabilities is distorted by a preference for one option letter in two model configurations, an effect that is known from earlier work \cite{zheng,pezeshkpour}, and we report every result both raw and after a label-free correction.
\item We measure the cost of 4-bit quantization for the three models and find that it differs by model: Gemma-2-9b is almost unaffected, whereas Bilge-9B and Qwen3-8B lose up to 9.7 and 11.0 points.
\item We test whether the weights of Bilge-9B, which uses the Qwen3 architecture, are derived from Qwen3-8B, and we find no similarity above the level of chance.
\end{enumerate}

\section{Related Work}

\textbf{Turkish evaluation resources:} TurBLiMP \cite{turblimp} follows the design of BLiMP \cite{blimp} and tests 16 grammatical phenomena of Turkish with minimal pairs. TurkishMMLU \cite{turkishmmlu} contains questions from the Turkish high-school curriculum. Belebele \cite{belebele} and XCOPA \cite{xcopa} are multilingual benchmarks of reading comprehension and causal commonsense that include Turkish. Cetvel \cite{cetvel} unifies tasks of language understanding, generation, and cultural capacity for Turkish and reports that Turkish-centric instruction-tuned models generally score below multilingual models. B\.ILGEM distributes Turkish translations of ARC \cite{arc}, PIQA \cite{piqa}, and HellaSwag \cite{hellaswag} together with the Bilge models \cite{bilge}.

\textbf{Scoring multiple-choice questions from letter probabilities:} Language models prefer particular option letters and are sensitive to the order of the options \cite{zheng,pezeshkpour}. Zheng et al.\ \cite{zheng} estimate the prior of a model over the letters and divide it out. We apply a simpler correction of the same kind, which uses the mean probability of each letter over the test items.

\textbf{Uncertainty and calibration:} Calibration is commonly summarized by the expected calibration error (ECE) \cite{guo}. Split conformal prediction turns the probabilities of a classifier into sets of labels with a guaranteed coverage \cite{sadinle,angelopoulos}, and Kumar et al.\ \cite{kumar} applied it to multiple-choice question answering with language models. We use the size of the conformal set as a second measure of how well a model narrows down an answer.

\textbf{Quantization across languages:} Marchisio et al.\ \cite{marchisio} report that the damage caused by quantization differs across languages and tasks and is underestimated by automatic metrics. Our measurements add a comparison across three models in one language.

\section{Method}

\subsection{Models, hardware, and software}

We evaluate Bilge-9B-Base (hereafter \B{}), Gemma-2-9b (\G{}), and Qwen3-8B-Base (\Q{}). \B{} follows the Qwen3 architecture with 36 layers and a hidden size of 4096, and it has its own tokenizer with a vocabulary of 144,000 entries. All three are base models, so no chat template or instruction is used.

All measurements were taken on one Apple M3 Max laptop with 64~GB of unified memory, with MLX and \texttt{mlx\_lm} 0.32.2 \cite{mlx}. We load each model with 16-bit floating-point weights (bf16), which is the precision of the released weights, and we also produce 4-bit versions of all three models and an 8-bit version of \B{} with the conversion tool of \texttt{mlx\_lm}. Only one model is held in memory at a time. Generation speed is the mean over five greedy generations of 200 tokens, and memory is reported in units of $2^{30}$ bytes.

\subsection{Tasks}\label{sec:tasks}

Table~\ref{tab:main} lists the ten multiple-choice tasks. ARC-TR, PIQA-TR, and HellaSwag-TR are the machine-translated sets that B\.ILGEM distributes. Belebele-tr and XCOPA-tr are the Turkish parts of the multilingual benchmarks. For TurkishMMLU we take 100 questions from each of nine subjects. We add the English originals of ARC and Belebele, which contain the same items as their Turkish versions, in order to separate the effect of the language from general ability.

\textbf{Culture and proverb sets:} We wrote two small sets for this study. The culture set has 100 four-option questions in ten categories of ten questions each, such as cuisine, folk music, handicrafts, customs, and regional knowledge, and it avoids textbook general knowledge. The proverb set has 60 questions, of which 30 ask for the missing part of a proverb and 30 ask for its meaning. The questions were drafted with the assistance of a large language model (Claude, Anthropic) and were reviewed by one of the authors, who is a native speaker of Turkish. The answers were not checked one by one against an independent source, and we return to this limitation in Section~\ref{sec:limits}.

\textbf{Grammar:} We sample 150 minimal pairs at random from each of the 16 phenomena of TurBLiMP \cite{turblimp}, which gives 2,400 pairs. A model is correct on a pair when it assigns a higher log-probability to the grammatical sentence than to the ungrammatical one. All models see the same pairs.

\textbf{Text prediction:} We measure bits per character (BPC) on two corpora. The first consists of 100 articles that were created on Turkish Wikipedia between 1 and 12 December 2026 (384,847 characters). These articles were written at most two weeks before the measurement, so it is unlikely that any of the models saw them in training. The second consists of 32 short stories by \"Omer Seyfettin (126,179 characters), which are in the public domain and are probably present in the training data of all three models. BPC is computed as in Eq.~(\ref{eq:bpc}):
\begin{equation}
\mathrm{BPC} = -\frac{1}{C}\sum_{t=1}^{T}\log_2 p(w_t \mid w_{<t}), \label{eq:bpc}
\end{equation}
where $w_1,\dots,w_T$ are the tokens of a corpus under the tokenizer of the model, $p(w_t \mid w_{<t})$ is the probability that the model assigns to token $w_t$ given the preceding tokens, and $C$ is the number of characters in the corpus. Because the measure is normalized by characters, it can be compared across models with different tokenizers.

\textbf{Tokenizer efficiency:} We count the tokens per whitespace-separated word on the Wikipedia corpus. We also compute the ratio of the token counts for the Turkish and English versions of the Belebele passages, which express the same content in both languages.

\subsection{Scoring of multiple-choice items}

Each prompt consists of a one-sentence header, five solved demonstrations from the same task, and the test question followed by ``Cevap:'' (``Answer:'' for the English tasks). The demonstrations are never test items. For the culture and proverb sets we wrote five additional demonstration items per set, so that all 100 and 60 questions are evaluated. PIQA-TR and XCOPA-tr take their demonstrations from the training and validation splits, and TurkishMMLU takes them from the development set of the same subject. For ARC, Belebele, and HellaSwag-TR, the first five items serve as demonstrations and are excluded from the test set. All models receive the same prompt text for the same item, although each model divides this text into tokens with its own tokenizer. We read the probabilities of the option letters at the next token and normalize them over the $K$ options, as stated in Eq.~(\ref{eq:letter}):
\begin{equation}
p_{ik} = \frac{P(\ell_k \mid x_i)}{\sum_{j=1}^{K} P(\ell_j \mid x_i)}, \label{eq:letter}
\end{equation}
where $x_i$ is the prompt of item $i$, $\ell_k$ is the token of the $k$-th option letter, and $P(\cdot \mid x_i)$ is the next-token distribution of the model. The raw prediction is the letter with the highest $p_{ik}$. In every model and task, the option letters received at least 96\% of the next-token probability on average.

A model that prefers one letter regardless of the question loses accuracy for a reason that is unrelated to its knowledge. We therefore compute a second, corrected prediction as in Eq.~(\ref{eq:debias}):
\begin{equation}
\hat{y}_i = \arg\max_{k}\; \frac{p_{ik}}{\bar{p}_k}, \qquad \bar{p}_k = \frac{1}{N}\sum_{i=1}^{N} p_{ik}, \label{eq:debias}
\end{equation}
where $N$ is the number of test items in the task and $\bar{p}_k$ is the mean probability of letter $k$ over these items. The correction uses no gold answers. It assumes that the correct answers are spread roughly evenly over the letters, and we therefore report raw accuracy as the primary result and corrected accuracy next to it.

\subsection{Statistical analysis}

We report accuracies with 95\% Wilson score intervals \cite{wilson}. We compare two models on the same items with the exact two-sided McNemar test \cite{mcnemar}, which uses only the items that exactly one of the two models answers correctly. Calibration is measured with the ECE over ten bins of the top probability \cite{guo}.

For conformal prediction we use the score of Sadinle et al.\ \cite{sadinle}, as stated in Eq.~(\ref{eq:score}):
\begin{equation}
s(x_i, k) = 1 - p_{ik}, \label{eq:score}
\end{equation}
where $p_{ik}$ is the probability from Eq.~(\ref{eq:letter}). We split the items of a task at random into two halves. On the first half, with $n$ items, we take the threshold $\hat{q}$ as the $\lceil (n+1)(1-\alpha)\rceil / n$ empirical quantile of the scores of the correct options, with $\alpha = 0.10$. On the second half, the prediction set of an item contains every option $k$ with $s(x_i, k) \le \hat{q}$. We report the coverage and the mean set size as averages over 500 random splits.

\subsection{Weight similarity}

Because \B{} uses the Qwen3 architecture, we test whether its weights were obtained by fine-tuning \Q{}. For each of the 144 attention projection matrices (query, key, value, and output in 36 layers), which have the same name and shape in the two models, we compute the absolute cosine similarity between the flattened matrices. A model that was fine-tuned from another keeps a similarity close to 1 in these matrices, whereas independently trained models give values close to 0. As a reference for unrelated matrices, we compute the same quantity between different layers of \Q{}.

\section{Results}

\subsection{Memory and speed}

\begin{table}[t]
\centering
\caption{Size on disk, peak memory, and generation speed on an Apple M3 Max with 64~GB of unified memory.}\label{tab:speed}
\small
\begin{tabular}{@{}lrrr@{}}
\toprule
Model & Disk (GB) & Peak memory (GB) & Tokens per second \\
\midrule
Bilge-9B, bf16 & 16.8 & 16.9 & 21.6 \\
Bilge-9B, 8-bit & 8.9 & 9.0 & 39.8 \\
Bilge-9B, 4-bit & 4.7 & 4.8 & 62.2 \\
\addlinespace
Gemma-2-9b, bf16 & 17.2 & 17.3 & 19.0 \\
Gemma-2-9b, 4-bit & 5.4 & 5.7 & 50.0 \\
\addlinespace
Qwen3-8B, bf16 & 15.3 & 15.3 & 23.5 \\
Qwen3-8B, 4-bit & 4.3 & 4.5 & 72.8 \\
\bottomrule
\end{tabular}
\end{table}

Table~\ref{tab:speed} shows that \B{} runs at full precision with a peak memory of 16.9~GB and generates 21.6 tokens per second. The 4-bit version needs 4.8~GB and generates 62.2 tokens per second. The three models have similar memory requirements at equal precision. Their speeds in tokens per second are not directly comparable, because the three tokenizers divide Turkish text into different numbers of tokens. When the speeds are converted with the tokens-per-word ratios of Table~\ref{tab:lang}, \B{} produces about 13.9 Turkish words per second at full precision, compared with 8.0 for \G{} and 8.7 for \Q{}. At 4 bits the values are about 40.0, 21.1, and 27.0 words per second. \B{} is therefore the fastest of the three models on Turkish text at both precisions, although \Q{} generates the most tokens per second. The conversion is approximate, because the ratios were measured on the recent-text corpus and not on the generated text. Scoring all 9,071 multiple-choice items and the language measurements for the three models at full precision and at 4 bits took one night on this laptop.

\subsection{Language foundation}

\begin{table}[t]
\centering
\caption{Grammar, text prediction, and tokenizer efficiency at full precision. Arrows give the better direction and the best value in each row is in bold.}\label{tab:lang}
\small
\begin{tabular}{@{}lrrr@{}}
\toprule
Measure & Bilge-9B & Gemma-2-9b & Qwen3-8B \\
\midrule
TurBLiMP accuracy (\%, $n=2{,}400$) $\uparrow$ & \textbf{95.4} & 91.2 & 70.1 \\
\addlinespace
Recent Wikipedia text (bits per character) $\downarrow$ & \textbf{0.671} & 0.721 & 1.094 \\
Literary text (bits per character) $\downarrow$ & \textbf{1.241} & 1.362 & 1.739 \\
\addlinespace
Tokens per Turkish word $\downarrow$ & \textbf{1.55} & 2.38 & 2.70 \\
Turkish-to-English token ratio on parallel text $\downarrow$ & \textbf{0.92} & 1.40 & 1.61 \\
\bottomrule
\end{tabular}
\end{table}

\B{} has the best value in all five rows of Table~\ref{tab:lang}. On TurBLiMP it reaches 95.4\%, compared with 91.2\% for \G{} and 70.1\% for \Q{}. The paired comparison in the last row of Table~\ref{tab:mcnemar} confirms the difference between \B{} and \G{}: 161 pairs are ranked correctly only by \B{} and 59 only by \G{}. Ellipsis is the weakest phenomenon for both \B{} (73\%) and \G{} (55\%). This agrees with the original evaluation of TurBLiMP, in which ellipsis was particularly difficult for the models that were tested \cite{turblimp}. \Q{} is below the chance level of 50\% on binding (19\%), determiners (37\%), and ellipsis (41\%), which means that it systematically prefers the ungrammatical sentence in these phenomena.

On recent Wikipedia text, \B{} needs 0.671 bits per character, \G{} 0.721, and \Q{} 1.094. The order is the same on the literary corpus, where all three models need more bits, possibly because the stories are a century old and use an older vocabulary.

The tokenizer of \B{} encodes a Turkish word in 1.55 tokens on average, compared with 2.38 for \G{} and 2.70 for \Q{}. A context window of a fixed number of tokens therefore holds 1.5 to 1.7 times more Turkish text with \B{}. \B{} is also the only one of the three that needs fewer tokens for the Turkish version of a passage than for the English version (ratio 0.92). For comparison, the \texttt{cl100k\_base} and \texttt{o200k\_base} tokenizers of the tiktoken library need 2.99 and 2.32 tokens per Turkish word on the same text.

\subsection{Multiple-choice tasks}

\begin{table}[t]
\centering
\caption{Raw accuracy (\%) with 95\% Wilson intervals on the multiple-choice tasks at full precision. $n$ is the number of test items and $K$ the number of options. The highest value in each row is in bold.}\label{tab:main}
\small
\begin{tabular}{@{}lrrlll@{}}
\toprule
Task & $n$ & $K$ & Bilge-9B & Gemma-2-9b & Qwen3-8B \\
\midrule
Culture (ours) & 100 & 4 & \textbf{82.0} {\scriptsize[73.3, 88.3]} & 73.0 {\scriptsize[63.6, 80.7]} & 44.0 {\scriptsize[34.7, 53.8]} \\
Proverbs (ours) & 60 & 4 & \textbf{68.3} {\scriptsize[55.8, 78.7]} & 56.7 {\scriptsize[44.1, 68.4]} & 20.0 {\scriptsize[11.8, 31.8]} \\
\addlinespace
ARC-TR & 1167 & 5 & 74.3 {\scriptsize[71.7, 76.7]} & \textbf{79.7} {\scriptsize[77.3, 81.9]} & 58.2 {\scriptsize[55.3, 61.0]} \\
PIQA-TR & 1838 & 2 & 73.6 {\scriptsize[71.5, 75.6]} & \textbf{76.0} {\scriptsize[73.9, 77.9]} & 54.8 {\scriptsize[52.6, 57.1]} \\
XCOPA-tr & 500 & 2 & 89.8 {\scriptsize[86.8, 92.2]} & \textbf{94.0} {\scriptsize[91.6, 95.8]} & 76.6 {\scriptsize[72.7, 80.1]} \\
Belebele-tr & 895 & 4 & 73.6 {\scriptsize[70.6, 76.4]} & \textbf{83.4} {\scriptsize[80.8, 85.6]} & 67.2 {\scriptsize[64.0, 70.1]} \\
HellaSwag-TR & 1549 & 4 & 62.8 {\scriptsize[60.4, 65.2]} & \textbf{80.4} {\scriptsize[78.3, 82.3]} & 57.5 {\scriptsize[55.0, 59.9]} \\
TurkishMMLU & 900 & 5 & 46.6 {\scriptsize[43.3, 49.8]} & \textbf{55.3} {\scriptsize[52.1, 58.6]} & 49.1 {\scriptsize[45.9, 52.4]} \\
\addlinespace
ARC (English) & 1167 & 5 & 73.4 {\scriptsize[70.8, 75.9]} & \textbf{88.6} {\scriptsize[86.7, 90.3]} & 77.4 {\scriptsize[74.9, 79.7]} \\
Belebele (English) & 895 & 4 & 77.1 {\scriptsize[74.2, 79.7]} & \textbf{91.6} {\scriptsize[89.6, 93.3]} & 87.0 {\scriptsize[84.7, 89.1]} \\
\bottomrule
\end{tabular}
\end{table}

\begin{figure}[t]
\centering
\includegraphics[width=0.82\linewidth]{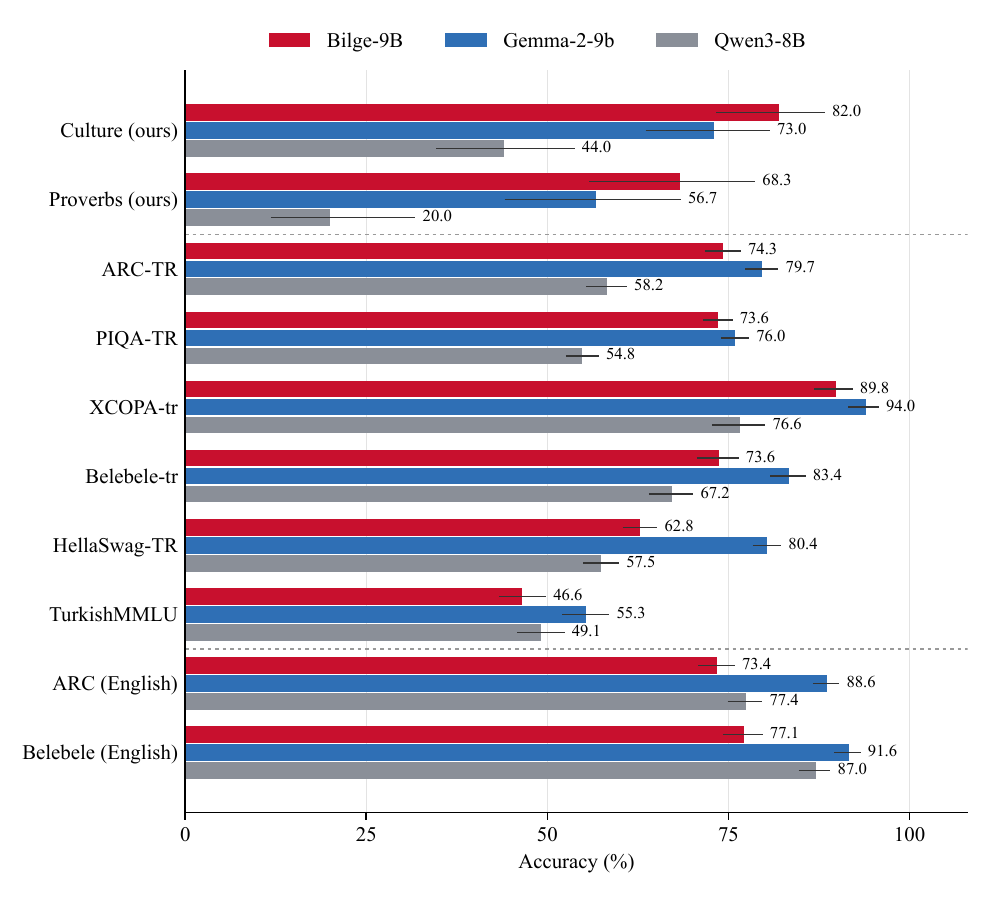}
\caption{Raw accuracies of Table~\ref{tab:main} with 95\% Wilson intervals. The dashed lines separate the two sets written for this study, the six Turkish benchmarks, and the two English benchmarks.}\label{fig:accuracy}
\end{figure}

\begin{table}[t]
\centering
\caption{Paired comparison of Bilge-9B and Gemma-2-9b on identical items. The columns give the number of items that only one of the two models answers correctly and the two-sided $p$ value of the exact McNemar test.}\label{tab:mcnemar}
\small
\begin{tabular}{@{}lrrr@{}}
\toprule
Task & Only Bilge-9B & Only Gemma-2-9b & $p$ \\
\midrule
Culture (ours) & 14 & 5 & 0.064 \\
Proverbs (ours) & 13 & 6 & 0.167 \\
ARC-TR & 90 & 153 & $<$0.001 \\
PIQA-TR & 232 & 275 & 0.062 \\
XCOPA-tr & 16 & 37 & 0.005 \\
Belebele-tr & 37 & 124 & $<$0.001 \\
HellaSwag-TR & 108 & 380 & $<$0.001 \\
TurkishMMLU & 103 & 182 & $<$0.001 \\
ARC (English) & 38 & 215 & $<$0.001 \\
Belebele (English) & 15 & 145 & $<$0.001 \\
\addlinespace
TurBLiMP & 161 & 59 & $<$0.001 \\
\bottomrule
\end{tabular}
\end{table}

Table~\ref{tab:main} and Figure~\ref{fig:accuracy} show three groups of tasks with three different outcomes.

\textbf{Culture and proverbs:} \B{} has the highest accuracy on both sets, with 82.0\% on culture and 68.3\% on proverbs. \Q{} reaches 44.0\% and 20.0\%, and on proverbs it cannot be distinguished from the chance level of 25\%. The margin of \B{} over \G{} is 9.0 and 11.7 points, and these sets are too small to establish it. As Table~\ref{tab:mcnemar} shows, 14 culture questions are answered correctly only by \B{} and 5 only by \G{} ($p = 0.064$), and the counts for proverbs are 13 and 6 ($p = 0.167$).

\textbf{Turkish benchmarks:} \G{} is ahead of \B{} on all six Turkish benchmarks. The difference is 17.6 points on HellaSwag-TR, 9.8 on Belebele-tr, 8.7 on TurkishMMLU, 5.4 on ARC-TR, and 4.2 on XCOPA-tr, and all five are significant in the paired test. The difference of 2.4 points on PIQA-TR is not significant ($p = 0.062$). \B{} is ahead of \Q{} on five of the six benchmarks, by 5.3 to 18.8 points. The exception is TurkishMMLU, on which \Q{} is 2.5 points higher and the intervals of the two models overlap.

\textbf{English benchmarks:} The order on the English tasks is \G{}, \Q{}, \B{}. \B{} obtains nearly the same accuracy on the Turkish and English versions of ARC (74.3\% and 73.4\%), whereas \Q{} loses 19.2 points on the same questions when they are asked in Turkish. The advantage of \B{} over \Q{} is therefore specific to Turkish.

\begin{table}[t]
\centering
\caption{Number of correct answers by category on the two sets written for this study. Each culture category has 10 questions.}\label{tab:culture}
\small
\begin{tabular}{@{}lrrr@{}}
\toprule
Category & Bilge-9B & Gemma-2-9b & Qwen3-8B \\
\midrule
Cuisine and regional dishes & 8 & \textbf{9} & 3 \\
Literature & \textbf{8} & 7 & 3 \\
Folk music, instruments, dances & \textbf{10} & 7 & 5 \\
Customs and daily life & \textbf{6} & 5 & 5 \\
Cinema, theatre, television & \textbf{8} & \textbf{8} & 4 \\
Handicrafts, architecture, museums & \textbf{8} & 5 & 2 \\
Regional knowledge & 8 & \textbf{9} & 5 \\
Language and vocabulary & \textbf{7} & \textbf{7} & \textbf{7} \\
History and cultural history & \textbf{9} & \textbf{9} & 6 \\
Sports and games & \textbf{10} & 7 & 4 \\
\midrule
Proverb completion (30) & \textbf{16} & 15 & 6 \\
Proverb meaning (30) & \textbf{25} & 19 & 6 \\
\bottomrule
\end{tabular}
\end{table}

Table~\ref{tab:culture} breaks the two small sets down by category. \B{} answers all ten questions correctly in folk music and in sports and games, and its weakest category is customs and daily life with six correct answers. On proverbs, the difference between \B{} and \G{} comes from the questions about meaning (25 against 19 of 30), whereas both models complete about half of the incomplete proverbs (16 and 15).

On TurkishMMLU, \B{} is close to \G{} in the verbal subjects (71 against 76 correct of 100 in philosophy, 42 against 40 in Turkish language and literature) and behind in the quantitative and factual subjects (31 against 51 in chemistry, 55 against 74 in geography, 31 against 43 in physics). In mathematics all three models score between 26 and 32, where chance is 20.

\subsection{Concentration on one option letter}\label{sec:letter}

\begin{table}[t]
\centering
\caption{Most frequently predicted letter, the share of items on which it is predicted (\%), and raw and corrected accuracy (\%). PIQA-TR and XCOPA-tr have two options, so a balanced model has a share near 50\%. HellaSwag-TR has four options.}\label{tab:letter}
\small
\begin{tabular}{@{}llcrrr@{}}
\toprule
Task & Model & Letter & Share & Raw & Corrected \\
\midrule
PIQA-TR & Bilge-9B & B & 54.2 & 73.6 & 73.6 \\
PIQA-TR & Bilge-9B, 4-bit & B & 93.8 & 56.5 & 63.9 \\
PIQA-TR & Gemma-2-9b & A & 58.5 & 76.0 & 76.7 \\
PIQA-TR & Qwen3-8B & A & 88.1 & 54.8 & 60.4 \\
\addlinespace
XCOPA-tr & Bilge-9B & B & 52.6 & 89.8 & 89.8 \\
XCOPA-tr & Bilge-9B, 4-bit & B & 74.0 & 75.6 & 83.8 \\
XCOPA-tr & Gemma-2-9b & A & 50.0 & 94.0 & 94.0 \\
XCOPA-tr & Qwen3-8B & B & 51.0 & 76.6 & 76.6 \\
\addlinespace
HellaSwag-TR & Bilge-9B & A & 39.4 & 62.8 & 64.9 \\
HellaSwag-TR & Bilge-9B, 4-bit & B & 43.5 & 54.4 & 59.5 \\
HellaSwag-TR & Gemma-2-9b & C & 26.6 & 80.4 & 80.4 \\
HellaSwag-TR & Qwen3-8B & D & 27.2 & 57.5 & 56.9 \\
\bottomrule
\end{tabular}
\end{table}

Table~\ref{tab:letter} shows that two configurations collapse onto one letter on the two-option tasks. The 4-bit \B{} predicts ``B'' on 93.8\% of the 1,838 PIQA-TR items, and \Q{} at full precision predicts ``A'' on 88.1\% of them. In these cases, raw accuracy understates what the model knows. The correction of Eq.~(\ref{eq:debias}) raises the 4-bit \B{} from 56.5\% to 63.9\% on PIQA-TR and from 75.6\% to 83.8\% on XCOPA-tr, and it raises \Q{} from 54.8\% to 60.4\% on PIQA-TR. \B{} and \G{} at full precision are balanced on these tasks and change by less than one point. On no task does the correction change the order of the three models at full precision.

\subsection{Cost of 4-bit quantization}

\begin{figure}[t]
\centering
\includegraphics[width=0.82\linewidth]{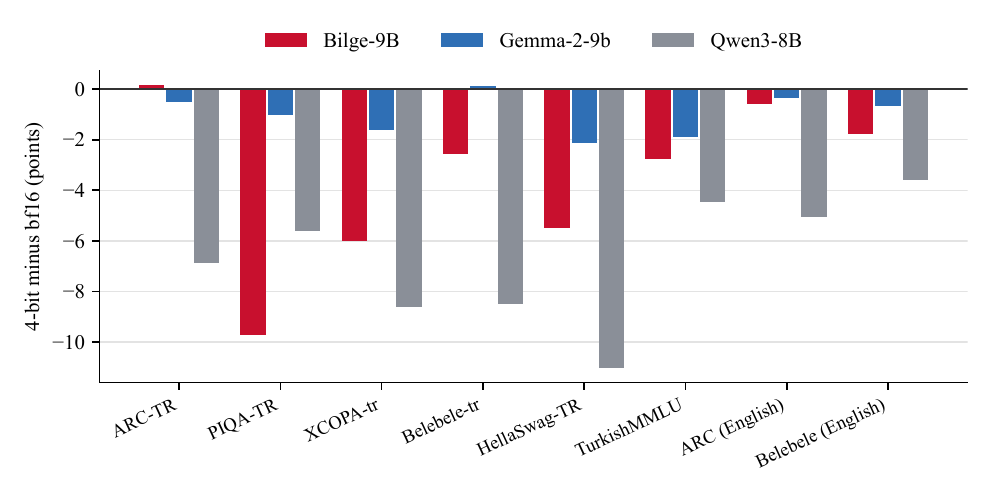}
\caption{Change in corrected accuracy from full precision to 4 bits on the eight benchmark tasks.}\label{fig:quant}
\end{figure}

\begin{table}[t]
\centering
\caption{Accuracy (\%) at full precision (bf16) and at 4 bits. ``Raw'' uses the letter with the highest probability, and ``Corr.'' uses the prediction of Eq.~(\ref{eq:debias}).}\label{tab:quant}
\footnotesize\setlength{\tabcolsep}{3.2pt}
\begin{tabular}{@{}l rrrr rrrr rrrr@{}}
\toprule
 & \multicolumn{4}{c}{Bilge-9B} & \multicolumn{4}{c}{Gemma-2-9b} & \multicolumn{4}{c}{Qwen3-8B} \\
\cmidrule(lr){2-5}\cmidrule(lr){6-9}\cmidrule(l){10-13}
 & \multicolumn{2}{c}{Raw} & \multicolumn{2}{c}{Corr.} & \multicolumn{2}{c}{Raw} & \multicolumn{2}{c}{Corr.} & \multicolumn{2}{c}{Raw} & \multicolumn{2}{c}{Corr.} \\
Task & bf16 & 4-bit & bf16 & 4-bit & bf16 & 4-bit & bf16 & 4-bit & bf16 & 4-bit & bf16 & 4-bit \\
\midrule
Culture (ours) & 82.0 & 79.0 & 82.0 & 79.0 & 73.0 & 71.0 & 77.0 & 75.0 & 44.0 & 34.0 & 49.0 & 36.0 \\
Proverbs (ours) & 68.3 & 66.7 & 75.0 & 65.0 & 56.7 & 60.0 & 58.3 & 60.0 & 20.0 & 26.7 & 28.3 & 36.7 \\
ARC-TR & 74.3 & 70.4 & 73.6 & 73.8 & 79.7 & 79.3 & 80.0 & 79.5 & 58.2 & 50.7 & 60.1 & 53.2 \\
PIQA-TR & 73.6 & 56.5 & 73.6 & 63.9 & 76.0 & 75.4 & 76.7 & 75.6 & 54.8 & 54.9 & 60.4 & 54.8 \\
XCOPA-tr & 89.8 & 75.6 & 89.8 & 83.8 & 94.0 & 93.2 & 94.0 & 92.4 & 76.6 & 65.2 & 76.6 & 68.0 \\
Belebele-tr & 73.6 & 74.7 & 76.2 & 73.6 & 83.4 & 83.5 & 83.8 & 83.9 & 67.2 & 58.4 & 68.0 & 59.6 \\
HellaSwag-TR & 62.8 & 54.4 & 64.9 & 59.5 & 80.4 & 77.6 & 80.4 & 78.2 & 57.5 & 41.3 & 56.9 & 45.8 \\
TurkishMMLU & 46.6 & 43.9 & 48.3 & 45.6 & 55.3 & 53.4 & 55.8 & 53.9 & 49.1 & 43.2 & 49.8 & 45.3 \\
ARC (English) & 73.4 & 70.1 & 74.1 & 73.5 & 88.6 & 88.3 & 88.3 & 87.9 & 77.4 & 71.4 & 76.9 & 71.9 \\
Belebele (English) & 77.1 & 79.0 & 81.0 & 79.2 & 91.6 & 91.2 & 91.8 & 91.2 & 87.0 & 82.3 & 86.5 & 82.9 \\
\bottomrule
\end{tabular}
\end{table}

Quantization to 4 bits does not affect the three models equally, as Figure~\ref{fig:quant} and Table~\ref{tab:quant} show. On the eight benchmark tasks, \G{} loses at most 2.1 points of corrected accuracy (2.8 points raw), both on HellaSwag-TR. \B{} loses 9.7 points on PIQA-TR, 6.0 on XCOPA-tr, and 5.5 on HellaSwag-TR in corrected accuracy, and it changes by less than 3 points on the other five tasks. \Q{} loses between 3.6 and 11.0 points on all eight tasks. In raw accuracy the losses of \B{} on PIQA-TR and XCOPA-tr are 17.1 and 14.2 points, and the difference from the corrected figures is the letter effect of Section~\ref{sec:letter}.

Quantization has a smaller effect on the measures that do not depend on option letters. At 4 bits, the TurBLiMP accuracy of \B{} falls only from 95.4\% to 95.1\%. The effect is larger for the BPC on recent text, which rises by 10\% for \B{} (from 0.671 to 0.739) and by 4\% for \G{} (from 0.721 to 0.751). \B{} still has a lower BPC than \G{} at 4 bits. The 8-bit version of \B{} scores 83.0\% on culture and 71.7\% on proverbs, which is within the intervals of the full-precision model. We did not run the 8-bit version on the larger tasks.

\subsection{Calibration and conformal sets}

\begin{table}[t]
\centering
\caption{Expected calibration error (ECE, \%), conformal coverage (Cov., \%, target 90), and mean size of the conformal set at full precision.}\label{tab:conformal}
\footnotesize\setlength{\tabcolsep}{4pt}
\begin{tabular}{@{}l rrr rrr rrr@{}}
\toprule
 & \multicolumn{3}{c}{Bilge-9B} & \multicolumn{3}{c}{Gemma-2-9b} & \multicolumn{3}{c}{Qwen3-8B} \\
\cmidrule(lr){2-4}\cmidrule(lr){5-7}\cmidrule(l){8-10}
Task & ECE & Cov. & Size & ECE & Cov. & Size & ECE & Cov. & Size \\
\midrule
Culture (ours) & 4.1 & 92.0 & 1.45 & 14.2 & 92.0 & 2.25 & 8.1 & 91.9 & 3.23 \\
Proverbs (ours) & 9.1 & 94.2 & 2.09 & 15.8 & 93.7 & 2.96 & 30.1 & 93.5 & 3.55 \\
ARC-TR & 1.9 & 90.6 & 1.59 & 3.8 & 90.1 & 1.37 & 5.7 & 90.2 & 2.28 \\
PIQA-TR & 7.0 & 95.8 & 1.66 & 6.1 & 91.7 & 1.36 & 18.6 & 92.3 & 1.74 \\
XCOPA-tr & 3.1 & 92.6 & 1.09 & 5.8 & 91.1 & 0.95 & 5.6 & 91.5 & 1.40 \\
Belebele-tr & 2.9 & 90.8 & 1.70 & 3.2 & 90.6 & 1.23 & 3.1 & 90.7 & 2.10 \\
HellaSwag-TR & 5.2 & 91.0 & 2.26 & 15.6 & 90.2 & 1.32 & 5.8 & 90.3 & 2.46 \\
TurkishMMLU & 2.9 & 91.2 & 3.28 & 3.3 & 90.1 & 2.64 & 5.1 & 90.2 & 3.02 \\
ARC (English) & 2.9 & 90.7 & 1.64 & 1.5 & 90.2 & 1.04 & 3.0 & 90.2 & 1.51 \\
Belebele (English) & 5.5 & 91.0 & 1.45 & 2.8 & 90.4 & 0.97 & 2.5 & 90.4 & 1.10 \\
\bottomrule
\end{tabular}
\end{table}

Table~\ref{tab:conformal} shows that the conformal sets reach the 90\% target for every model and task, with coverages between 90.1\% and 95.8\%. The mean size of the set measures how far a model narrows down the answer at this coverage. On the culture set, \B{} needs 1.45 options on average, whereas \G{} needs 2.25 and \Q{} 3.23 of the four options. On the Turkish benchmarks the smallest sets belong to \G{} (1.37 on ARC-TR and 1.23 on Belebele-tr). \B{} is well calibrated on the larger tasks, with an ECE between 1.9\% and 7.0\%. \G{} has an ECE of 15.6\% on HellaSwag-TR, where it is the most accurate model and is underconfident.

\subsection{Weight similarity with Qwen3-8B}

The mean absolute cosine similarity between the 144 corresponding attention matrices of \B{} and \Q{} is 0.0003, and the largest single value is 0.0013. The reference value between different layers of \Q{} is 0.0004. The feed-forward layers of the two models also differ in width (14,336 and 12,288). \B{} therefore shares the architecture of Qwen3 and none of its weights, which is consistent with the statement of the developers that the model was trained from scratch.

\FloatBarrier
\section{Discussion}

The results describe a model whose strength is the Turkish language itself. \B{} is the best of the three models on every measure that depends mainly on the form of Turkish, namely grammatical judgments, the prediction of unseen text, and tokenization. It is also at least as good as \G{} on questions about Turkish culture, with a margin that a larger set would have to confirm. On benchmarks that require reading a passage, choosing a plausible continuation, or recalling curriculum facts, \G{} is ahead by 2.4 to 17.6 points. The English results suggest that this gap reflects general ability, because \G{} is 15.2 points ahead of \B{} on English ARC, where knowledge of Turkish plays no role. The same comparison shows where \B{} is strong. When the same items are asked in Turkish instead of English, the raw accuracy of \B{} changes by $+0.9$ points on ARC and $-3.5$ points on Belebele, whereas \G{} loses between 8 and 9 points and \Q{} between 19 and 20 points on both benchmarks.

\textbf{Role of the response format:} The two groups of results also differ in how they are measured. TurBLiMP, BPC, and tokenizer efficiency are read directly from the probabilities that a model assigns to Turkish text, and \B{} is ahead on all of them. Every benchmark on which \G{} is ahead requires the model to map its answer to an option letter after five demonstrations. Earlier work reports that direct probability measurements and prompted judgments can disagree \cite{hu_levy}, that additional task demands lower measured performance \cite{hu_frank}, and that option letters introduce a bias of their own \cite{zheng,pezeshkpour}. Part of the gap between \B{} and \G{} may therefore come from the letter format and not from weaker comprehension. Our data do not settle this question. Two observations speak against the format as the only cause: \B{} is not behind on the culture and proverb sets, which are also scored from letters, and the correction of Eq.~(\ref{eq:debias}) does not change the order of the models on any task. A direct test would score the same items by the log-probability of each full answer text, and we leave it for future work.

\textbf{Relation to the scores on the model card:} The model card of \B{} reports accuracies of 54.4, 58.4, and 72.9 on ARC-TR, HellaSwag-TR, and PIQA-TR for \B{} and of 57.0, 58.0, and 69.6 for \G{} \cite{bilge}. Our accuracies for \B{} on HellaSwag-TR and PIQA-TR (62.8 and 73.6) are close to these values, whereas our accuracies for \G{} are much higher (80.4 and 76.0), and the order of the two models on these tasks is reversed. We cannot explain the difference, because the protocol behind the card is not published. Our protocol uses five demonstrations and letter probabilities, and a protocol without demonstrations or with scoring of full answers may rank the models differently. The absolute numbers of the two evaluations should therefore not be compared.

\textbf{Practical use:} A user who needs Turkish text to be processed economically benefits from \B{} through its tokenizer, which fits 1.5 to 1.7 times more Turkish text into the same context. A user who needs the highest accuracy on comprehension tasks in a 4-bit deployment is better served by \G{}, which keeps its accuracy under quantization. \B{} is a base model, and none of our measurements describes the quality of the answers that an instruction-tuned version would give to a user.

\subsection{Limitations}\label{sec:limits}

\begin{enumerate}
\item The culture and proverb sets are small (100 and 60 items), were drafted with the assistance of a language model, and were reviewed by one native speaker without item-by-item verification against independent sources. The difference between \B{} and \G{} on these sets is not significant.
\item We use one prompt format and one set of demonstrations per task. The letter effect in Section~\ref{sec:letter} indicates that the results can be sensitive to the format, and the correction of Eq.~(\ref{eq:debias}) assumes balanced answer keys. TurBLiMP and BPC do not use option letters and are not subject to this effect.
\item ARC-TR, PIQA-TR, and HellaSwag-TR are machine translations. We do not separate the part of the 17.6-point gap on HellaSwag-TR that is caused by the language of the translation from the part that is caused by commonsense knowledge.
\item We do not measure the quality of generated text. In informal trials, \B{} produced fluent Turkish, entered repetition loops under greedy decoding, and stated wrong facts, such as an incorrect founding year for a university. We did not run the same trials with \G{} and \Q{}, and we expect that such errors are not specific to \B{}.
\item TurBLiMP was published in 2025, after the releases of Gemma~2 and Qwen3 and before that of Bilge. We cannot rule out that TurBLiMP items were part of the training data of \B{}, which would favor it on this benchmark.
\item TurkishMMLU is represented by 900 of its questions, and the 8-bit version of \B{} was evaluated only on the two small sets.
\item All measurements come from one machine and one run. The scoring is deterministic, so repeated runs would give the same accuracies, but speed and memory were measured on a single device.
\end{enumerate}

\section{Conclusion}

We evaluated Bilge-9B-Base on one laptop and compared it with Gemma-2-9b and Qwen3-8B-Base under one fixed protocol. The main findings are as follows.
\begin{enumerate}
\item \B{} runs at full precision in 16.9~GB of memory at 21.6 tokens per second, and the complete evaluation of three models at two precisions took one night on a laptop.
\item \B{} is the best of the three models in Turkish grammar (95.4\% on TurBLiMP), in the prediction of recent Turkish text (0.671 bits per character), and in tokenizer efficiency (1.55 tokens per word).
\item \B{} has the highest accuracy on our culture (82.0\%) and proverb (68.3\%) sets, and its margin over \G{} is not statistically significant at these sample sizes.
\item \G{} is ahead of \B{} on all six Turkish benchmarks of comprehension, commonsense, and curriculum knowledge, significantly on five of them. \B{} is ahead of \Q{} on seven of the eight Turkish tasks. When the same items are asked in Turkish instead of English, \B{} loses at most 3.5 points of raw accuracy, compared with 8 to 9 points for \G{} and 19 to 20 points for \Q{}.
\item Quantization to 4 bits costs \B{} up to 9.7 points and \Q{} up to 11.0 points of corrected accuracy, whereas \G{} loses at most 2.1 points. The grammar accuracy of \B{} is unchanged at 4 bits.
\item The weights of \B{} show no similarity to those of \Q{} (mean absolute cosine 0.0003), although the two models share an architecture.
\end{enumerate}
These findings apply to the 9-billion-parameter base model. The instruction-tuned members of the Bilge family, including the larger model that is based on a different architecture, require a separate evaluation with generated answers.

\section*{Acknowledgments}
The authors thank everyone who contributed to the preparation and open release of the Bilge models.

\section*{Statement of independence}
This is an independent evaluation. T\"UB\.ITAK B\.ILGEM did not contribute to, review, or endorse this work.

\section*{Data and code availability}
The evaluation scripts and a description of the procedure are kept at \url{https://github.com/drferhatu/bilge-9b-local-eval}, and the repository will be made public when the paper is published. The culture and proverb sets and the per-item outputs of all models are available from Ferhat U\c{c}ar on request (\texttt{fucar@firat.edu.tr}). Bilge-9B-Base is distributed under the Bilge Community License (\url{https://bilge.gov.tr/license}), Gemma-2-9b under the Gemma Terms of Use, and Qwen3-8B-Base under Apache-2.0. The benchmark files distributed by B\.ILGEM were used for evaluation only.

\section*{Use of generative AI}
Generative AI tools (Claude, Anthropic) were used for linguistic refinement and grammar correction, for assistance with the structure of the software code, and for drafting the culture and proverb questions as described in Section~\ref{sec:tasks}. No AI tools were used to generate the reported results or to draw the conclusions. All AI-assisted outputs were critically evaluated and validated by the authors, who assume full responsibility for the final manuscript.

\bibliographystyle{unsrtnat}
\bibliography{refs}
\end{document}